\documentclass[aps,amsmath,amssymb]{revtex4-2}
\usepackage{txfonts}
\usepackage{algorithmic}
\usepackage{algorithm}
\usepackage{graphicx}
\usepackage{bm}
\usepackage{url}
\usepackage{color}
\usepackage{svg}

\begin{document}

\title{Characterizing task-dependent reservoir performance with Koopman-based descriptors}

\author{Yamato Sakurai and Jun Ohkubo}

\affiliation{Graduate School of Science and Engineering, Saitama University, Sakura, Saitama, 338--8570 Japan}

\begin{abstract}
Reservoir computing requires sufficiently rich dynamics, but increasing dynamical complexity does not necessarily improve performance. Quantifying task-relevant complexity is therefore important for understanding and comparing different reservoirs. We propose two complementary descriptors derived using kernel extended dynamic mode decomposition with a Nystr\"om approximation: angular-frequency entropy $H_{\omega}$, measuring frequency diversity in the approximate spectrum, and retained rank $r_{\mathrm{ret}}$, measuring the effective dimension of the resolved kernel feature space. We investigate their relationships with performance through numerical parameter sweeps of a mixed echo state network and an optoelectronic oscillator reservoir model on Mackey--Glass, Lorenz, R\"ossler, and tenth-order nonlinear autoregressive moving-average (NARMA10) tasks. We find that high-performing reservoirs exhibit characteristic, task-dependent combinations of effective feature dimension and temporal-frequency diversity. Across both reservoir models, good performance is associated with task-specific ranges of these descriptors, rather than with a general trend toward higher rank or greater frequency diversity.
\end{abstract}

\maketitle

  \section{Introduction}
  \label{sec:introduction}

Reservoir computing (RC) is a computational framework that uses
an input-driven dynamical system to transform temporal information
and trains only its output layer
\cite{Jaeger2001,Maass2002,Luko2009}.
Training only the output layer can reduce training cost
\cite{Koster2026,Cisneros2022,Barbosa2022}.
RC also provides a framework for exploiting physical dynamics
as computational resources.
This approach has motivated implementations using optical and
optoelectronic systems, electronic circuits, and spin systems
\cite{Appeltant2011,Paquot2012,Torrejon2017,Nakajima2020,Tanaka2019}.
From a physics perspective, these implementations raise a
fundamental question: how do the nonlinear dynamics of a
driven physical system determine its ability to process
information and perform a learning task?
Understanding this relationship requires identifying the
dynamical properties that support good performance.

Intuitively, richer reservoir dynamics might be expected to
provide a wider range of computationally useful features
and thus improve performance.
However, greater dynamical complexity does not necessarily
translate into better task performance: increasing state
dimension or strengthening recurrent coupling does not
always improve RC performance.
The information-processing capacity of a finite-dimensional
reservoir is bounded, and retaining input history can compete
with generating nonlinear features
\cite{Dambre2012,Inubushi2017}.
Moreover, task-relevant information must remain accessible
to the readout \cite{Legenstein2007}.
For example, an excessively contracting reservoir rapidly
forgets its initial conditions, but also loses useful input
history because input-induced perturbations decay quickly
\cite{Jaeger2001Memory,Inubushi2017}.
Conversely, strengthening recurrent coupling can destabilize
the input-driven dynamics and disrupt generalized synchronization
with the input, leaving persistent dependence on initial
conditions \cite{Yildiz2012,Carroll2020}.
Increasing nonlinearity can enrich the available features
while reducing linear memory capacity
\cite{Dambre2012,Inubushi2017}.
Good performance therefore requires reservoir dynamics that
balance memory and nonlinear processing in a way suited to
the input statistics and task requirements, while keeping
the relevant information accessible to the readout
\cite{Legenstein2007,Cramer2020,Carroll2020}.

The echo state property (ESP) is a basic requirement of RC. Under the same input
history, states starting from different initial conditions asymptotically
converge, so that the reservoir state is determined uniquely by the input history
rather than by the initial condition \cite{Jaeger2001,Yildiz2012}. A widely used
rule of thumb for echo state networks (ESNs) is to set the spectral radius of the
recurrent weight matrix below unity, although this condition is generally neither
necessary nor sufficient for the ESP \cite{Yildiz2012}. In the foreword to the RC
volume referenced in this study, Jaeger explicitly criticizes the view that a
reservoir near a stability boundary, or at the ``edge of chaos,'' invariably
achieves the best performance \cite{Jaeger2021Foreword}. Consistent with this
argument, Cramer et al. experimentally showed that criticality can impair
performance on simple tasks and that the optimum approaches the critical point
only as task complexity increases \cite{Cramer2020}. Carroll likewise showed that
performance deteriorates when approaching the stability boundary destroys
generalized synchronization or when the reservoir dynamics do not match the task
\cite{Carroll2020}. The optimal operating regime therefore depends on both the
input and the task, and the ESP boundary of an input-driven system, the chaos
boundary of an autonomous system, and the optimum for learning performance should
not be identified with one another
\cite{Jaeger2021Foreword,Cramer2020,Carroll2020}.

Choosing reservoir parameters that yield dynamics suited to
a given task is a challenge shared by different reservoir implementations. The design variables governing internal dynamics differ among
implementations: an ESN is commonly controlled through quantities such as the
spectral radius of its recurrent matrix, activation function, and leak rate,
whereas a physical reservoir is controlled through quantities such as gain,
delay, bias, and filter bandwidth. Because these design variables are not common
physical quantities in direct one-to-one correspondence, a relation between an
individual parameter and performance in one implementation cannot be transferred
unchanged to another. In addition to evaluation within implementation-specific
parameter spaces, it is therefore useful to develop a common description for
comparing the relation between the dynamical properties of the generated state
time series and performance across different reservoirs.

In this study, we investigate whether Koopman-based descriptors
of reservoir dynamics can characterize task-dependent performance
across different implementations
\cite{Koopman1931,Mezic2005,Budisic2012}.
Using the kernel extended dynamic mode decomposition (kEDMD) algorithm
\cite{Williams2015_KEDMD}, we obtain two complementary descriptors:
angular-frequency entropy $H_{\omega}$, which measures the
diversity of frequencies in the approximate spectrum, and
retained rank $r_{\mathrm{ret}}$, which characterizes the effective
dimension of the numerically resolved kernel feature space.
We examine their relationships with task performance through
numerical experiments on a mixed ESN as a
representative network-based reservoir and a reservoir model based on an
optoelectronic oscillator (OEO) as an example of a physical reservoir
\cite{Jaeger2001,Inubushi2017,Appeltant2011,Paquot2012}.
Our objective is to assess whether temporal-frequency diversity
and effective feature dimension jointly provide common
coordinates for comparing reservoir performance without relying
on implementation-specific control parameters, and to identify
the combinations associated with good performance for different
tasks.

The descriptors are estimated from reservoir-state sequences
generated under a prescribed input protocol.
They therefore characterize the observed input-driven dynamics,
rather than an intrinsic spectrum of the unforced reservoir.
We use the term ``input-conditioned'' in this sense; the input
is not explicitly included as a state variable in the
approximated operator.

The remainder of this paper is organized as follows.
Section~\ref{sec:koopman_viewpoint} introduces the Koopman
operator and the interpretation of its spectrum.
Section~\ref{sec:reservoir_models} describes the reservoir
computing framework and the two reservoir models.
Section~\ref{sec:spectral_statistics} defines the proposed
descriptors, and Sect.~\ref{sec:numerical_experiments}
presents the numerical procedures and benchmark tasks.
Section~\ref{sec:results} presents and discusses the results,
and Sect.~\ref{sec:conclusion} concludes the paper.
Appendices~\ref{app:edmd} and~\ref{app:kedmd} provide details
of the extended dynamic mode decomposition (EDMD) algorithm and the kEDMD algorithm, respectively.

  \section{Koopman Operator and Spectrum}
  \label{sec:koopman_viewpoint}

This section introduces the Koopman operator for autonomous dynamical systems
and the interpretation of its spectrum. Its application to input-driven
reservoirs is discussed in Sect.~\ref{subsec:input_conditioned_spectrum},
after the reservoir computing framework and models are introduced.
Because the Koopman operator is generally infinite-dimensional, a
finite-dimensional approximation is required to estimate it from finite time
series. A representative numerical method is the EDMD algorithm, which constructs an operator on a
finite-dimensional subspace spanned by observables \cite{Williams2015_EDMD}.
The kEDMD algorithm extends this approach to a high-dimensional feature space
through a kernel method without explicitly enumerating the observables
\cite{Williams2015_KEDMD}. Details of these numerical algorithms are given in
Appendices~\ref{app:edmd} and \ref{app:kedmd}.

\subsection{Koopman operator for autonomous dynamical systems}
\label{subsec:koopman_autonomous}

Consider the discrete-time nonlinear dynamical system
\begin{equation}
  \bm{x}_{n+1}=\bm{F}(\bm{x}_n),
  \qquad \bm{x}_n\in\mathcal{M}\subseteq\mathbb{R}^{d}.
  \label{eq:discrete_dynamical_system}
\end{equation}
Here, $\bm{F}:\mathcal{M}\to\mathcal{M}$ is generally nonlinear. For a scalar
observable $g:\mathcal{M}\to\mathbb{C}$ on the state $\bm{x}$, the Koopman
operator $\mathcal{K}$ advances the observable by composition with the state
map $\bm{F}$ \cite{Koopman1931,Mezic2005,Budisic2012}. Specifically,
\begin{equation}
  (\mathcal{K}g)(\bm{x})=g(\bm{F}(\bm{x})).
  \label{eq:koopman_definition}
\end{equation}
Although the state map $\bm{F}$ is
nonlinear, $\mathcal{K}$ is linear on the space of observables; in general,
however, it is infinite-dimensional.

A Koopman eigenfunction $\varphi_j$ and eigenvalue $\lambda_j\in\mathbb{C}$
satisfy
\begin{equation}
  \mathcal{K}\varphi_j=\lambda_j\varphi_j.
  \label{eq:koopman_eigenfunction}
\end{equation}
Consequently, along a trajectory,
\begin{equation}
  \varphi_j(\bm{x}_n)=\lambda_j^n\varphi_j(\bm{x}_0),
  \label{eq:eigenfunction_time_evolution}
\end{equation}
and the temporal evolution of a nonlinear dynamical system is exponential in
the eigenfunction coordinates. When a vector-valued observable
$\bm{g}(\bm{x})\in\mathbb{C}^{m}$ admits an eigenfunction expansion,
\begin{equation}
  \bm{g}(\bm{x}_n)
  =\sum_j\lambda_j^n\varphi_j(\bm{x}_0)\bm{\xi}_j,
  \label{eq:koopman_mode_expansion}
\end{equation}
where $\bm{\xi}_j$ is the Koopman mode
\cite{Rowley2009,Schmid2010,Tu2014}. Thus, an eigenvalue specifies temporal
evolution, an eigenfunction maps a state to the corresponding eigenfunction
coordinate, and a mode describes how that component appears in the observed
coordinates.

For a sampling interval $\Delta t$, a continuous-time complex growth rate is
defined from a nonzero discrete-time eigenvalue using the principal logarithm as
\begin{equation}
  \nu_j=\frac{\log\lambda_j}{\Delta t}
  =\sigma_j+i\omega_j,
  \label{eq:continuous_time_eigenvalue}
\end{equation}
where
\begin{equation}
  \sigma_j=\frac{\log|\lambda_j|}{\Delta t},
  \qquad
  \omega_j=\frac{\arg\lambda_j}{\Delta t}.
  \label{eq:sigma_omega_definition}
\end{equation}
Here, $\sigma_j<0$, $\sigma_j\simeq0$, and $\sigma_j>0$ indicate decay,
long persistence, and growth, respectively. We use the principal argument
to define the signed angular frequency $\omega_j$; its magnitude
$|\omega_j|$ gives the oscillation frequency. The principal statistics
compared with performance in this study are the entropy of the signed
$\omega_j$ distribution and the retained rank of the
numerically resolved kernel feature space. Their definitions are given in
Sect.~\ref{sec:spectral_statistics}.

  \section{Reservoir Computing Models}
  \label{sec:reservoir_models}

\subsection{Reservoir computing framework}
\label{subsec:rc_framework}

\begin{figure}[tb]
  \centering
  \includegraphics[width=\linewidth]{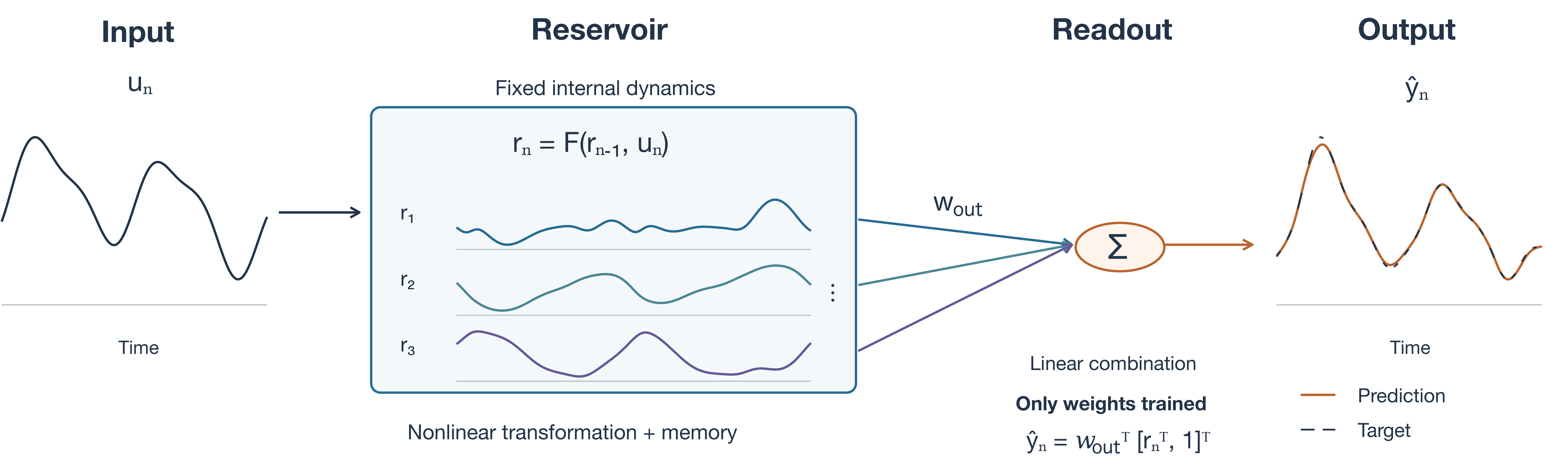}
  \caption{(Color online) Basic framework of reservoir computing. The input drives a fixed
  reservoir, generating state variables that reflect the input history.
  A linear readout combines these variables to approximate the target signal.
  Only the readout weights are trained.}
  \label{fig:reservoir_computing}
\end{figure}

Figure~\ref{fig:reservoir_computing} illustrates the basic framework of
reservoir computing. An input sequence $\bm{u}_n\in\mathbb{R}^{d_u}$, where
$d_u$ is the input dimension, drives a reservoir whose internal
parameters remain fixed during training. The resulting state
$\bm{r}_n\in\mathbb{R}^{N}$, where $N$ is the number of reservoir nodes,
represents the reservoir response to the current and past inputs.
A trainable readout maps this state to an output
$\widehat{y}_n\in\mathbb{R}$, and its weights are fitted to approximate the target signal
$y_n\in\mathbb{R}$. All tasks considered here have scalar inputs ($d_u=1$).
In this study, we use a linear readout with an intercept,
\begin{equation}
  \widehat{y}_n
  =\bm{w}_{\mathrm{out}}^{\top}
  \begin{bmatrix}\bm{r}_n^{\top} & 1\end{bmatrix}^{\top},
  \label{eq:linear_readout}
\end{equation}
where $\bm{w}_{\mathrm{out}}\in\mathbb{R}^{N+1}$ contains the $N$ state
weights and an intercept as its last component. Ridge regression determines
\begin{equation}
  \bm{w}_{\mathrm{out}}
  =\arg\min_{\bm{w}}
  \left\{
  \sum_{n\in\mathcal{T}_{\mathrm{train}}}
  \left(y_n-\bm{w}^{\top}\widetilde{\bm{r}}_n\right)^2
  +\gamma\|\bm{w}\|_2^2
  \right\}.
  \label{eq:ridge_readout}
\end{equation}
Here, $\widetilde{\bm{r}}_n=[\bm{r}_n^{\top},1]^{\top}\in\mathbb{R}^{N+1}$
is the augmented state, $\mathcal{T}_{\mathrm{train}}$ is the set of training
time indices, and $\gamma\geq0$ is the regularization coefficient.
In the numerical experiments, the intercept is excluded from the
regularization penalty, which is applied only to the $N$ state weights.
Because the internal parameters are not trained
and only the readout is optimized, performance depends on how effectively the
reservoir dynamics represent the input history as features accessible to a
linear readout.

The ESP means that, under the same input sequence,
reservoir states starting from different initial conditions converge to one
another, so that the influence of the initial state is lost
\cite{Jaeger2001,Yildiz2012}. This is a basic condition preventing states
associated with the training data from retaining dependence on arbitrary
initial conditions, but satisfying the ESP does not itself guarantee high
performance. Performance simultaneously depends on retaining information up
to the required delay, generating the nonlinear features required by the task,
and distributing those features in a form accessible to the readout
\cite{Dambre2012,Inubushi2017}.

\subsection{Mixed ESN}
\label{subsec:esn_model}

ESNs are widely used reservoir models with explicitly specified recurrent
connections and node responses \cite{Jaeger2001,Jaeger2004,Luko2009}.
We therefore use a mixed ESN as a numerical reference, allowing the proportion
of nonlinear nodes to be varied within a common network architecture.
Implementing a large network of individually connected nodes in hardware,
however, can impose substantial interconnection requirements
\cite{Appeltant2011}. To examine whether our descriptors also apply to a
reservoir architecture suited to physical implementation, we additionally
study the delay-based OEO model in Sect.~\ref{subsec:oeo_model}.

The mixed ESN state update is
\begin{equation}
  \bm{r}_{n+1}
  =(1-\alpha)\bm{r}_n
  +\alpha\bm{f}\!\left(
  W_{\mathrm{res}}\bm{r}_n
  +W_{\mathrm{in}}\bm{u}_{n+1}
  +\bm{b}
  \right),
  \label{eq:esn_update}
\end{equation}
where $W_{\mathrm{res}}\in\mathbb{R}^{N\times N}$ is the recurrent weight
matrix, $W_{\mathrm{in}}\in\mathbb{R}^{N\times d_u}$ is the input weight
matrix, $\bm{b}\in\mathbb{R}^{N}$ is the bias vector, and
$0<\alpha\leq1$ is the leak rate. The activation map
$\bm{f}:\mathbb{R}^{N}\to\mathbb{R}^{N}$ acts componentwise.
After generation, $W_{\mathrm{res}}$ is scaled so that its spectral
radius equals the control parameter $\rho_{\mathrm{ESN}}$.

\begin{figure}[tb]
  \centering
  \includegraphics[width=\linewidth]{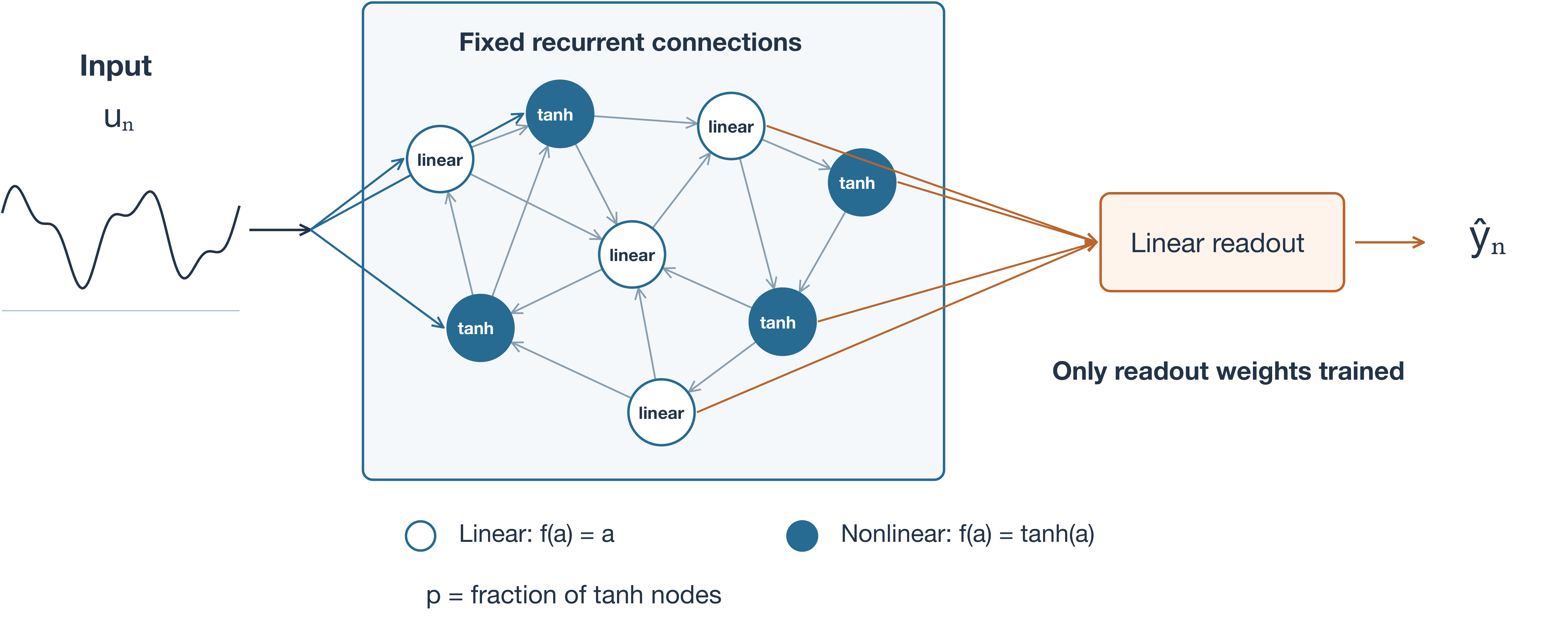}
  \caption{(Color online) Mixed ESN containing linear and tanh nodes coupled through a shared
  recurrent network. The parameter $p$ specifies the fraction of tanh nodes.
  Input and recurrent weights remain fixed during training; only the linear
  readout weights are fitted to the target signal.}
  \label{fig:mixed_esn}
\end{figure}

In the mixed ESN, the activation function is assigned to each node as follows:
\begin{equation}
  f_i(a)=
  \begin{cases}
    \tanh(a), & i\in\mathcal{I}_{\tanh},\\
    a,        & i\in\mathcal{I}_{\mathrm{lin}}.
  \end{cases}
  \label{eq:mixed_activation}
\end{equation}
Here, $a\in\mathbb{R}$ is the input to a node's activation function, and
$\mathcal{I}_{\tanh}$ and $\mathcal{I}_{\mathrm{lin}}$ are the index sets
of tanh and linear nodes, respectively. They form a disjoint partition of
$\{1,\ldots,N\}$; $|\mathcal{I}_{\tanh}|$ denotes the number of tanh nodes.
Figure~\ref{fig:mixed_esn} illustrates this architecture.
The fraction of tanh nodes is
\begin{equation}
  p=\frac{|\mathcal{I}_{\tanh}|}{N}.
  \label{eq:mixture_rate}
\end{equation}
The limits $p=0$ and $p=1$ correspond to fully linear and fully tanh ESNs,
respectively. Because the two node types are coupled through the same recurrent
matrix, they do not form independent subreservoirs. Linear nodes
receive signals that have passed through nonlinear nodes, and tanh nodes
receive histories retained by linear nodes. Thus, $p$ does not strictly
separate memory and nonlinear components; rather, it controls the fraction of
nonlinear updates in the state transformation of the network as a whole.

We vary $p$, $\rho_{\mathrm{ESN}}$, the leak rate, input gain, and bias
strength and examine the resulting performance distribution for a fixed node
count and input sequence. Because its internal equations can be controlled
explicitly, the mixed ESN serves as a reference system for interpreting the
spectral structures observed in the physical reservoir.

\subsection{OEO reservoir}
\label{subsec:oeo_model}

\begin{figure}[tb]
  \centering
  \includegraphics[width=\linewidth]{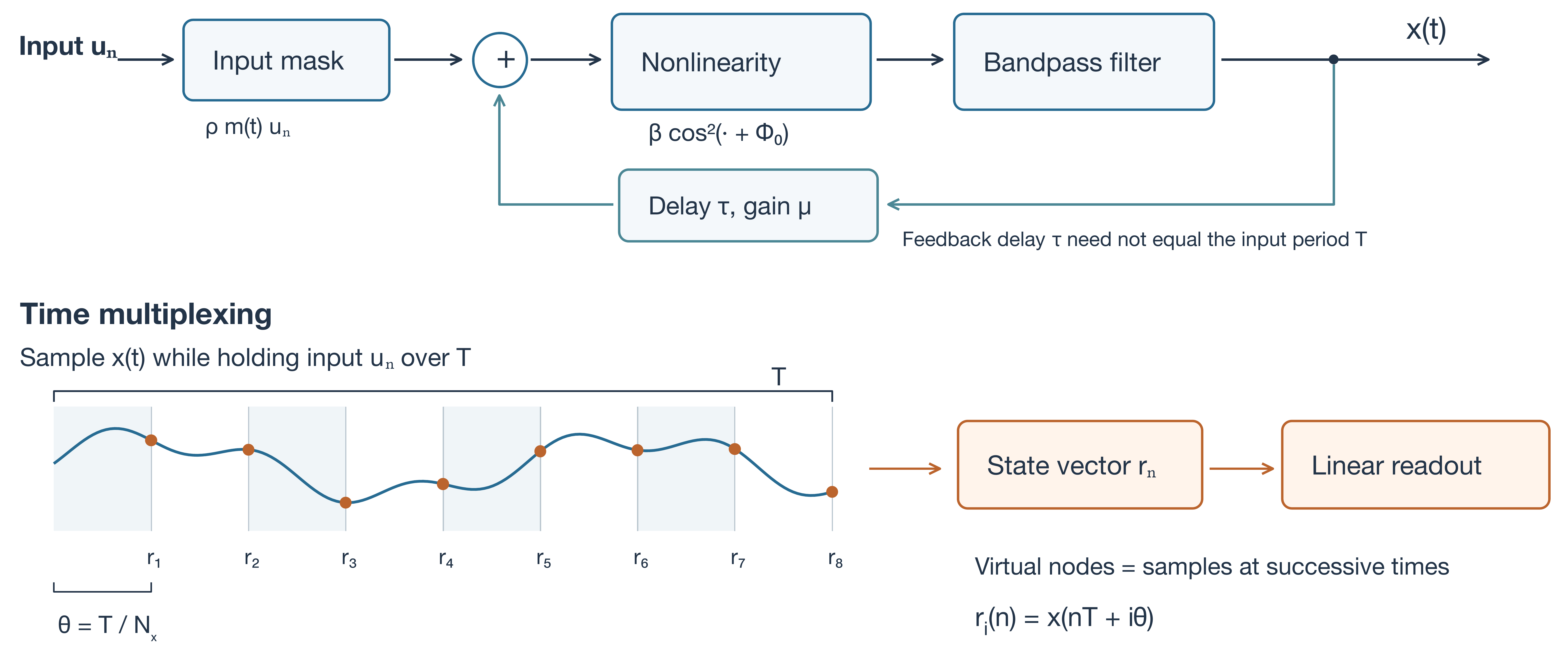}
  \caption{(Color online) OEO reservoir with delayed feedback and time multiplexing. The
  masked input and delayed signal drive a nonlinear modulator followed by a
  bandpass filter. Sampling the loop state at intervals $\theta$ within each
  input period $T$ forms a virtual-node state vector for the linear readout.}
  \label{fig:oeo_reservoir}
\end{figure}

Delay-based reservoirs use time multiplexing to generate many virtual nodes
from a single nonlinear element, reducing the number of physical components
and connections required \cite{Appeltant2011}. As an established example of
this approach, we numerically study an OEO reservoir model based on the
nonlinear response of a Mach--Zehnder modulator and delayed feedback
\cite{Paquot2012}. Figure~\ref{fig:oeo_reservoir} shows the feedback loop and
the construction of virtual nodes. The normalized state equations are
\begin{align}
  \tau_L\frac{dx}{dt}
  &=-\left(1+\frac{\tau_L}{\tau_H}\right)x(t)-y(t)
  +\beta\cos^2\!\left[\mu x(t-\tau)+\rho m(t)u(t)+\Phi_0\right],
  \label{eq:oeo_x}\\
  \tau_H\frac{dy}{dt}
  &=x(t).
  \label{eq:oeo_y}
\end{align}
The modulator has a squared-cosine response, with $\cos^2 a=(\cos a)^2$.
Here, $x(t)$ is the fast state of the feedback loop and $y(t)$ is the slow
state arising from the bandpass filter. The low-pass time constant $\tau_L$
sets the upper cutoff frequency $f_L$, whereas the high-pass time constant
$\tau_H$ sets the lower cutoff frequency $f_H$, according to
\begin{equation}
  f_L=\frac{1}{2\pi\tau_L},
  \qquad
  f_H=\frac{1}{2\pi\tau_H}.
  \label{eq:filter_time_constants}
\end{equation}
The parameters $\beta$, $\mu$, and $\rho$ are the normalized loop gain,
delayed-feedback signal strength, and input-modulation strength, respectively;
$m(t)$ is an input mask that is constant for each virtual node within a macro
step, $\Phi_0$ is the modulator bias phase, and $\tau$ is the feedback delay.
The scalar input $u(t)$ is held constant during each macro step.

Time multiplexing constructs a high-dimensional state from a single delayed
state. A macro step holding one input has duration $T$ and is divided into
$N_x$ virtual nodes with spacing
\begin{equation}
  \theta=\frac{T}{N_x}.
  \label{eq:virtual_node_spacing}
\end{equation}
The reservoir state at macro step $n$ is
\begin{equation}
  \bm{r}_n=
  \begin{bmatrix}
    x(nT+\theta)&x(nT+2\theta)&\cdots&x(nT+N_x\theta)
  \end{bmatrix}^{\top}.
  \label{eq:oeo_virtual_state}
\end{equation}
Thus, the state dimension in Sect.~\ref{subsec:rc_framework} is $N=N_x$.
A mismatch between the delay $\tau$ and input period $T$ changes the coupling
structure between adjacent macro steps and virtual nodes. In addition, the
part of the squared-cosine response sampled by the dynamics depends on
$\Phi_0$, the influence
of delayed feedback depends jointly on $\beta$ and $\mu$, and the input
modulation range depends on $\rho$. These parameters therefore do not correspond independently to single
computational functions; they jointly determine memory, nonlinearity, and
stability.

In the numerical experiments, we sweep the OEO parameters under common input
sequences and readout conditions to obtain parameter settings with different
task performance. We then apply Koopman analysis to the virtual-node state
time series obtained at each setting and compare the results with those from the mixed
ESN.

\subsection{Reservoir dynamics under a fixed input protocol}
\label{subsec:input_conditioned_spectrum}

We now describe how the kEDMD algorithm is applied to the input-driven reservoir dynamics
introduced above. For both reservoir models, we write the state update as
\begin{equation}
  \bm{r}_{n+1}=\bm{F}(\bm{r}_n,\bm{u}_{n+1}),
  \label{eq:input_driven_reservoir}
\end{equation}
where $\bm{r}_n$ denotes the reservoir state after processing the input at step
$n$. For each task, we fix the input-generation rule and the input sequence and
collect the state snapshot pairs
\begin{equation}
  \{(\bm{r}_n,\bm{r}_{n+1})\}_{n=1}^{M}.
  \label{eq:reservoir_snapshot_pairs}
\end{equation}
We apply the kEDMD algorithm to these pairs using only the reservoir states as observations.

Because the state evolution also depends on the external input, the estimated
operator describes the temporal relationships observed under the prescribed
input protocol. Its spectrum is therefore used as an empirical descriptor of
the input-driven dynamics, rather than as an intrinsic Koopman spectrum of the
unforced reservoir. Applying the same state kernel and estimation procedure
to both models allows us to compare spectral structures across reservoir
implementations and parameter settings.

\section{Proposals: Koopman Descriptors of Reservoir Dynamics}
\label{sec:spectral_statistics}

We propose using two complementary descriptors obtained from the kEDMD algorithm to
characterize the aspects of reservoir dynamical complexity associated with
task performance. Angular-frequency entropy $H_{\omega}$ describes the
diversity of oscillation frequencies in the approximate spectrum, while
retained rank $r_{\mathrm{ret}}$ describes the effective dimension of the
numerically resolved kernel feature space. These descriptors address distinct
questions: how diverse are the temporal variations represented by the spectrum,
and how many feature directions are resolved from the state data?
A large feature dimension does not by itself imply diverse temporal structure,
and frequency diversity alone does not specify the feature dimension.
We therefore examine both descriptors to characterize the combinations of
temporal-frequency diversity and effective feature dimension associated with
good performance for each task.

Although the decay rate $\sigma_j$ provides a physical
interpretation of the persistence of each eigencomponent, it is not included
among the principal aggregate statistics used for performance comparisons in
this paper. Furthermore, $r_{\mathrm{ret}}$ is not determined from $\sigma_j$,
but from numerical truncation of the eigenvalues of the Gram matrix as described
below.

\subsection{Angular-frequency entropy}
\label{subsec:omega_entropy}

We divide the signed angular frequencies $\omega_j$ obtained from
Eq.~\eqref{eq:sigma_omega_definition} into $K$ equal-width bins over
$[-\pi/\Delta t,\pi/\Delta t]$. Nonfinite and zero eigenvalues are excluded.
Let $n_k$ be the number of eigenvalues in bin $k$, and let
$N_{\lambda}$ be the total number of eigenvalues used in the analysis. We define
\begin{equation}
  p_k=\frac{n_k}{N_{\lambda}},
  \label{eq:omega_histogram_probability}
\end{equation}
and the normalized angular-frequency entropy
\begin{equation}
  H_{\omega}
  =-\frac{1}{\log K}
  \sum_{k:p_k>0}p_k\log p_k.
  \label{eq:omega_entropy}
\end{equation}
We use $K=12$ and count each eigenvalue with equal weight. The limits
$H_{\omega}=0$ and $H_{\omega}=1$ correspond to all counted eigenvalues
falling in one signed-frequency bin and being distributed uniformly among
all 12 bins, respectively. Complex-conjugate eigenvalues are counted
separately at positive and negative frequencies; they represent a conjugate
pair rather than two distinct oscillation frequencies. Thus, $H_{\omega}$
quantifies the spread of the signed-frequency distribution and is not the
entropy obtained by folding the spectrum onto $|\omega_j|$.
Components with different frequency magnitudes can contribute different
temporal variations, potentially providing
a richer set of responses for representing task-relevant temporal patterns.
This motivates using $H_{\omega}$ as a descriptor of the temporal aspect of
dynamical complexity. However, it does not directly measure nonlinearity or
the usefulness of those components to the readout.
We do not assume that a higher $H_{\omega}$ always implies better
performance; instead, we test whether high-performing reservoirs occupy a
task-dependent range of $H_{\omega}$.

\subsection{Retained rank}
\label{subsec:retained_rank}

In the Nystr\"om approximation, numerically small directions are first truncated
after the eigendecomposition of the landmark Gram matrix. A cumulative-mass
threshold is then applied to the reduced Gram matrix constructed from all
samples to select the feature directions used in the Koopman eigenvalue
problem. After the first landmark-Gram truncation, let the remaining $q$
positive Gram eigenvalues be ordered as $s_1\le\cdots\le s_q$ and define their
cumulative mass by
\begin{equation}
  c_j=\frac{\sum_{i=1}^{j}s_i}{\sum_{i=1}^{q}s_i},
  \qquad
  j_{\delta}=\min\{j\in\{1,\ldots,q\}:c_j\ge\delta\}.
  \label{eq:retained_rank_cutoff}
\end{equation}
We discard the directions with indices $j<j_{\delta}$ and define the retained
rank as
\begin{equation}
  r_{\mathrm{ret}}=q-j_{\delta}+1.
  \label{eq:retained_rank}
\end{equation}
We set $\delta=10^{-8}$. Equations~\eqref{eq:retained_rank_cutoff} and
\eqref{eq:retained_rank} state explicitly that the smallest-eigenvalue
directions preceding the first cumulative-mass crossing are removed. Therefore,
$r_{\mathrm{ret}}$ is not the exact number of nonzero Koopman eigenvalues. It
is a numerical, data-dependent statistic describing the effective dimension
occupied by the data in the reproducing-kernel Hilbert space under fixed
choices of kernel, bandwidth, landmark count, sample count, and threshold.

If $r_{\mathrm{ret}}$ is too small, the state time series may excite too few
feature directions to produce the state separation required by the task. A
large $r_{\mathrm{ret}}$ may indicate a rich state expansion, but can also
include redundant directions, input fluctuations, or weak directions that are
unstable under finite sampling. We therefore interpret its relationship with
performance together with that of $H_{\omega}$, rather than assuming a
monotonic relation with $r_{\mathrm{ret}}$ alone.

\subsection{Performance measure}
\label{subsec:nmse_definition}

Performance on the test interval is evaluated using the normalized mean squared
error (NMSE)
\begin{equation}
  \mathrm{NMSE}
  =\frac{N_{\mathrm{test}}^{-1}
    \sum_{n\in\mathcal{T}_{\mathrm{test}}}
    (\widehat{y}_n-y_n)^2}
  {\operatorname{Var}_{\mathcal{T}_{\mathrm{test}}}(y_n)+\varepsilon}.
  \label{eq:nmse}
\end{equation}
Here, $\mathcal{T}_{\mathrm{test}}$ is the set of test time indices and
$N_{\mathrm{test}}=|\mathcal{T}_{\mathrm{test}}|$ is the number of test
samples. The quantities $y_n$ and $\widehat{y}_n$ are the target and predicted
outputs, respectively. The notation
$\operatorname{Var}_{\mathcal{T}_{\mathrm{test}}}(y_n)$ denotes the variance
of the target over the test interval, computed with normalization
$N_{\mathrm{test}}^{-1}$. The small positive constant $\varepsilon$ prevents
division by zero when this variance vanishes. Smaller NMSE indicates better
prediction accuracy. We primarily use $\log_{10}(\mathrm{NMSE})$ for
comparisons and visualization.
Because both $H_{\omega}$ and $r_{\mathrm{ret}}$ depend on finite data and
numerical settings, neither provides a universal threshold. Across reservoir
implementations, we use the same sample count, landmark count, rank threshold,
number of bins, and standardization rule and compare relative locations and the
reproducibility of performance bands within each task.

\section{Settings for Numerical Experiments}
\label{sec:numerical_experiments}

We first describe the performance-evaluation and spectral-analysis procedures
common to the OEO reservoir and mixed ESN, and then specify the generation
conditions for each learning task. This organization separates the task-specific
inputs and targets from the reservoir-evaluation conditions held fixed across all
tasks.

\subsection{Common experimental settings}
\label{subsec:common_experimental_settings}

\paragraph{Common performance-evaluation procedure.}
Both the OEO reservoir and mixed ESN contain $N=100$ nodes, and the same input
sequence is supplied at every parameter point. After the task input
sequence is generated, the first 500 reservoir updates are discarded as
a reservoir-state washout. For the Lorenz and R\"ossler tasks, this washout is
separate from the discarded initial integration steps when generating the input
trajectories, as described in Sects.~\ref{subsec:lorenz_experiment} and
\ref{subsec:rossler_experiment}. The washout is followed by 2500 points for
readout training, 500 points for
regularization selection, and 1000 points for final testing. Each node state is
standardized using the mean and standard deviation of the training interval, and
the same transformation is applied to the validation and test intervals. The
readout is given by Eq.~\eqref{eq:linear_readout}, with the standardized
reservoir state used in place of $\bm{r}_n$. It includes an intercept but
does not contain the input directly.
For each task and parameter point, the ridge coefficient is selected from
$\{10^{-10},10^{-8},10^{-6},10^{-4},10^{-2}\}$ by minimizing validation
NMSE. Although the internal parameters in
Tables~\ref{tab:oeo_parameter_grid} and
\ref{tab:mixed_esn_parameter_grid} are swept in this numerical study,
adjusting such parameters may be constrained by hardware in physical
reservoirs. By contrast, the readout regularization coefficient
$\gamma$ can be selected for each fixed reservoir configuration
without changing its state trajectory or spectral descriptors.
We therefore select $\gamma$ by validation to avoid undervaluing
a reservoir state owing to unsuitable readout regularization.
The reported performance is conditional on this selection. Readout weights
for each coefficient are estimated using only the training
interval; the weights selected on the validation interval are applied to the test
interval without retraining. NMSE is defined by Eq.~\eqref{eq:nmse}. The random seeds used to generate
the input sequences, OEO input mask, initial histories, and ESN weights are stored
to ensure reproducibility.

\paragraph{Common parameter sweeps.}
For the OEO reservoir, we fix $f_L=100\,\mathrm{MHz}$,
$T=10\,\mu\mathrm{s}$, $N_x=100$, and $\theta=T/N_x$ and evaluate all
363000 combinations in Table~\ref{tab:oeo_parameter_grid}. The linear part of
the bandpass filter is discretized exactly under a zero-order hold, and the
squared-cosine nonlinear term is updated at every virtual-node interval $\theta$.

\begin{table}[tb]
 \caption{Common OEO parameter grid.}
 \label{tab:oeo_parameter_grid}
 \centering
 \begin{tabular}{cl}
  \hline
  Parameter & Values \\
  \hline
  $\beta$ & $0.1,0.5,1.0,1.5,2.5$ \\
  $\mu$ & $0,0.25,0.5,1.0,2.0$ \\
  $\rho$ & $0.005,0.01,0.02,0.03,0.05,0.1,0.3,0.7,1.5,2,3$ \\
  $\Phi_0/\pi$ & $-0.50,-0.45,-0.40,-0.375,-0.35,-0.30,-0.275,$ \\
  & $-0.25,-0.225,-0.20,-0.15,-0.125,-0.10,-0.05,0$ \\
  $f_H$ [Hz] & $250,500,750,10^3,2\times10^3,5\times10^3,10^4,2\times10^4$ \\
  $\tau/T$ & $0.90,0.95,0.98,0.99,1.00,1.01,1.02,1.05,1.08,1.10,1.15$ \\
  \hline
 \end{tabular}
\end{table}

For the mixed ESN, recurrent-matrix sparsity is fixed at $0.8$ and the
activation-node placement seed at 2, and all 32400 combinations in
Table~\ref{tab:mixed_esn_parameter_grid} are evaluated. Here, $s_W$ is the
seed used to generate the recurrent and input weights, and $g_b=0$ denotes no
bias. In addition to spectral radius, the sweep varies leak rate, input gain,
nonlinear-node ratio, and bias to generate diverse internal dynamics.

\begin{table}[tb]
 \caption{Common mixed-ESN parameter grid.}
 \label{tab:mixed_esn_parameter_grid}
 \centering
 \begin{tabular}{cl}
  \hline
  Parameter & Values \\
  \hline
  tanh-node ratio $p$ & $0,0.25,0.5,0.75,1$ \\
  spectral radius $\rho_{\mathrm{ESN}}$ & $0.1,0.3,0.5,0.7,0.85,0.95,1.05,1.2$ \\
  leak rate $\alpha$ & $0.05,0.1,0.2,0.3,0.5,1$ \\
  input gain $g_{\mathrm{in}}$ & $0.05,0.1,0.3,0.5,1$ \\
  weight seed $s_W$ & $0,1,2$ \\
  bias gain $g_b$ & $0,0.005,0.01,0.05,0.1,0.5,1,2,3$ \\
  \hline
 \end{tabular}
\end{table}

\paragraph{Common stratified sampling and kEDMD conditions.}
To compare the full performance range without applying the kEDMD algorithm to every parameter
point, we sort, separately for each task, the population of finite points
satisfying $0\le\mathrm{NMSE}\le1$. Candidate bands Q1--Q5 are defined by
percentile intervals 0--1, 20--30, 45--55, 70--80, and 99--100, respectively,
and at most 100 points are selected from each band. To avoid selecting only
neighboring parameters from the same performance band, each parameter axis is
normalized to $[0,1]$, and points far from previously selected points are chosen
sequentially. If fewer than 100 Q1 candidates are available, all available points
are used. This stratified sample is intended for comparisons among performance
bands, not for estimating population frequencies or an unweighted overall
correlation.

For each selected point, we construct $M=40000$ pairs
$(\bm{r}_n,\bm{r}_{n+1})$ after a 500-step washout. Each node is standardized
using the mean and standard deviation over the analysis interval, and the
Gaussian state kernel $K_x$ is used. Its bandwidth $\epsilon_x$ is the median
distance estimated from 50000 randomly sampled state pairs. We sample $L=2048$
landmarks without replacement from all $M$ points using a fixed seed and construct
a Nystr\"om approximation. For landmark-Gram eigenvalues $w_j$, directions
satisfying $w_j\leq\max(10^{-12},10^{-10}\max(w_{\max},1))$ are removed, where
$w_{\max}=\max_j w_j$. A cumulative-mass threshold of $10^{-8}$ is then applied
to the reduced Gram matrix, and no explicit maximum rank is imposed. The same values $M=40000$ and $L=2048$ are used in every comparison.

\subsection{Benchmark tasks}
\label{subsec:benchmark_tasks}

We use four tasks to examine how the relationship between the proposed
descriptors and performance depends on the input statistics and target mapping.
Mackey--Glass prediction is an established RC benchmark
\cite{Jaeger2004}, and reservoir observers have been used to reconstruct
unobserved variables of the Lorenz and R\"ossler systems
\cite{Nathe2023}. NARMA10 has also been used to evaluate optoelectronic
reservoirs \cite{Paquot2012}. Here, we compare one-step prediction of a
deterministic delay sequence, reconstruction of an unobserved component of
deterministic chaotic dynamics, and a nonlinear response to stochastic input.
The following subsections specify the input and target for each task and the
data-generation settings used in this study; the common evaluation procedure
is given in Sect.~\ref{subsec:common_experimental_settings}.

\subsubsection{Mackey--Glass}
\label{subsec:mackey_glass_experiment}

We use a discrete-time version of the Mackey--Glass (MG) delay model
\cite{MackeyGlass1977}, generating the sequence by
\begin{equation}
  x_{n+1}=x_n+\frac{0.2x_{n-17}}{1+x_{n-17}^{10}}-0.1x_n,
  \label{eq:mg_task}
\end{equation}
and the task predicts $y_n=x_{n+1}$ from $u_n=x_n$. This one-step prediction
task for scalar delay chaos requires the reservoir state to reconstruct the
evolution of a partially observed delay system. After discarding the initial
transient, a single deterministic sequence is divided chronologically into the
common intervals described above.

\subsubsection{Lorenz}
\label{subsec:lorenz_experiment}

The Lorenz system \cite{Lorenz1963} is
\begin{align}
  \dot{x}&=10(y-x),\\
  \dot{y}&=x(28-z)-y,\\
  \dot{z}&=xy-\frac{8}{3}z.
  \label{eq:lorenz_task}
\end{align}
It is integrated with a fourth-order Runge--Kutta method using a step size of
$0.01$. The first 2000 integration steps are discarded to remove
the initial transient of the Lorenz trajectory before sampling every 5 steps.
This task-generation discard precedes and is independent of the 500-update
reservoir washout in Sect.~\ref{subsec:common_experimental_settings}. The $x$
component is normalized to $[-1,1]$ and supplied as input, and
the simultaneous $z$ component is the target. This $x\to z$ task reconstructs
an unobserved component from a partial observation of low-dimensional,
aperiodic chaos.

\subsubsection{R\"ossler}
\label{subsec:rossler_experiment}

The R\"ossler system \cite{Rossler1976} is
\begin{align}
  \dot{x}&=-y-z,\\
  \dot{y}&=x+0.2y,\\
  \dot{z}&=0.2+z(x-5.7).
  \label{eq:rossler_task}
\end{align}
It is integrated by a fourth-order Runge--Kutta method with step size $0.01$.
The first 5000 integration steps are discarded to remove the
initial transient of the R\"ossler trajectory before sampling every 50 steps.
This task-generation discard precedes and is independent of the 500-update
reservoir washout in Sect.~\ref{subsec:common_experimental_settings}. The $x$
component is normalized to $[-1,1]$ and supplied as input, and
the simultaneous $z$ component is the target. This is the same type of partial
observation task as for the Lorenz system, but the R\"ossler system has a more
phase-coherent rotational structure. It therefore serves as a control for
testing whether the relation between spectral statistics and performance is
reproduced for a deterministic input with temporal structure distinct from MG
and Lorenz dynamics.

\subsubsection{NARMA10}
\label{subsec:narma10_experiment}

For independent uniform random input $u_n\sim U(0,0.5)$, the tenth-order
nonlinear autoregressive moving-average (NARMA10) task
\cite{Paquot2012} is defined by
\begin{equation}
  y_{n+1}=0.3y_n+0.05y_n\sum_{i=0}^{9}y_{n-i}
  +1.5u_{n-9}u_n+0.1.
  \label{eq:narma10_task}
\end{equation}
Only $u_n$ is supplied to the reservoir, and $y_n$ is read out. NARMA10 is
therefore not a one-step prediction task for an autonomous system, but a
stochastically driven task requiring finite input history and nonlinear
products. It is used as a contrast to the deterministic MG, Lorenz, and
R\"ossler sequences.

\section{Results for Numerical Experiments}
\label{sec:results}

We compare the retained rank $r_{\mathrm{ret}}$ and angular-frequency entropy
$H_{\omega}$ with task performance for the mixed ESN and OEO reservoir.
Each figure contains two scatter plots of the same sampled parameter settings:
panel (a) shows retained rank versus $\log_{10}(\mathrm{NMSE})$, and the
panel (b) shows angular-frequency entropy versus the same error measure.
Each point represents one reservoir parameter setting, and lower positions on
the vertical axis indicate better performance. All points use the same color;
performance is encoded by their vertical positions. The horizontal bands reflect
the stratified sampling of performance bands described in
Sect.~\ref{subsec:common_experimental_settings}. Their density should therefore
not be interpreted as the frequency of such settings in the full parameter grid.

For each task, we present the mixed ESN first and the OEO reservoir second.
We first examine the horizontal spread of the lowest-error band in each panel
and then its overlap with higher-error bands. Reading the two panels together
shows which ranges of effective feature dimension and temporal-frequency
diversity are associated with good performance. Axis ranges differ between
figures, so comparisons should use the numerical scales.

\subsection{Mackey--Glass}
\label{subsec:results_mg}

\begin{figure*}[!tbp]
 \centering
 \includegraphics[width=0.90\textwidth]{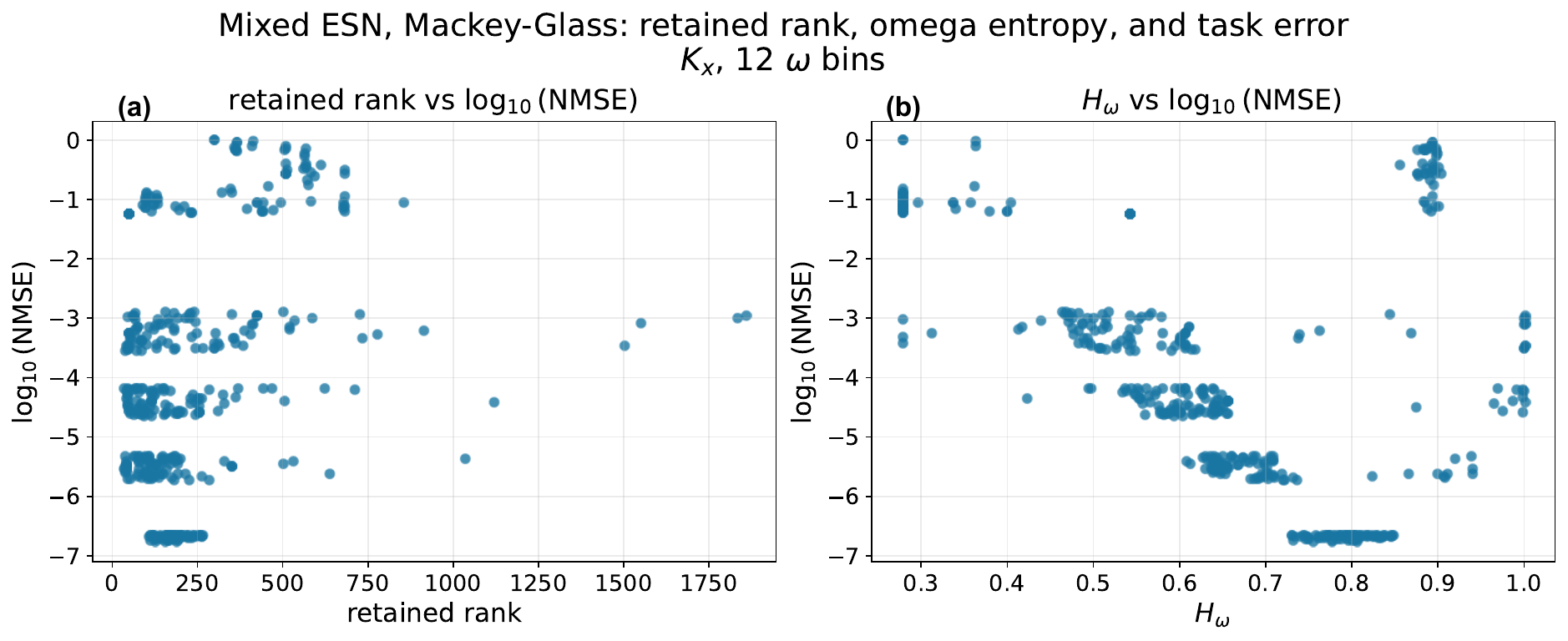}
 \caption{(Color online) Spectral descriptors and performance for the MG task using the mixed ESN. (a) Retained rank versus $\log_{10}(\mathrm{NMSE})$. (b) Angular-frequency entropy versus the same error measure. Both panels show the same sampled parameter settings; lower values on the vertical axis indicate better performance.}
 \label{fig:mg_esn_rank_entropy_nmse}
\end{figure*}

\begin{figure*}[!tbp]
 \centering
 \includegraphics[width=0.90\textwidth]{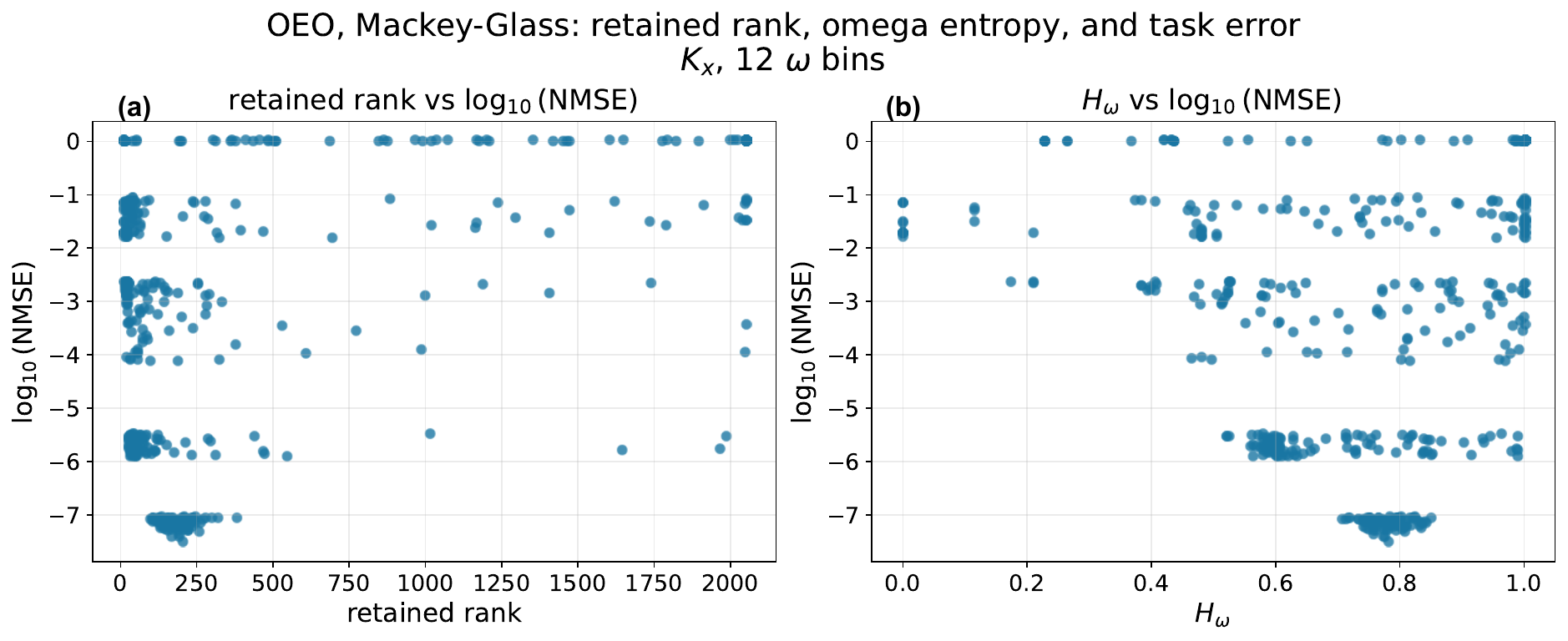}
 \caption{(Color online) Spectral descriptors and performance for the MG task using the OEO reservoir. (a) Retained rank versus $\log_{10}(\mathrm{NMSE})$. (b) Angular-frequency entropy versus the same error measure. Both panels show the same sampled parameter settings; lower values on the vertical axis indicate better performance.}
 \label{fig:mg_oeo_rank_entropy_nmse}
\end{figure*}

Figures~\ref{fig:mg_esn_rank_entropy_nmse} and
\ref{fig:mg_oeo_rank_entropy_nmse} show the MG prediction results.
In both models, the lowest-error band is concentrated at retained ranks of a
few hundred or less and at entropy values around $0.8$. In the left panels,
higher-error settings also occur at similarly low ranks, so low rank alone
does not identify the best performance. In the right panels, settings with
entropy closer to unity can have larger errors than those in the best band.
Thus, the best sampled MG performance is associated with a limited range of
frequency diversity and a relatively small effective feature dimension,
rather than with the largest value of either descriptor.

Reservoir settings with similar values of an individual descriptor
can exhibit substantially different errors. Considering both
descriptors provides a more informative characterization of the
high-performing MG reservoirs: their dynamics combine a relatively
small effective feature dimension with a limited range of
temporal-frequency diversity.

\subsection{Lorenz $x\to z$}
\label{subsec:results_lorenz}

\begin{figure*}[!tbp]
 \centering
 \includegraphics[width=0.90\textwidth]{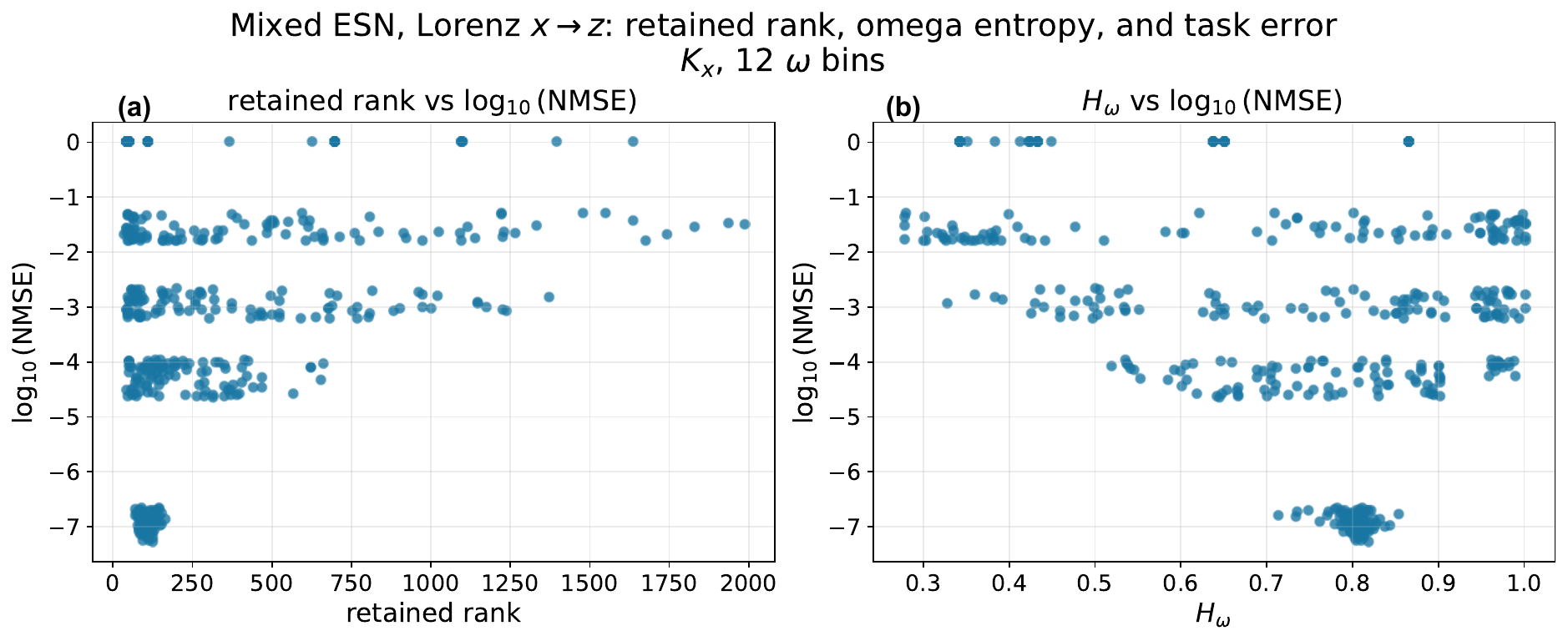}
 \caption{(Color online) Spectral descriptors and performance for the Lorenz $x\to z$ task using the mixed ESN. (a) Retained rank versus $\log_{10}(\mathrm{NMSE})$. (b) Angular-frequency entropy versus the same error measure. Both panels show the same sampled parameter settings; lower values on the vertical axis indicate better performance.}
 \label{fig:lorenz_esn_rank_entropy_nmse}
\end{figure*}

\begin{figure*}[!tbp]
 \centering
 \includegraphics[width=0.90\textwidth]{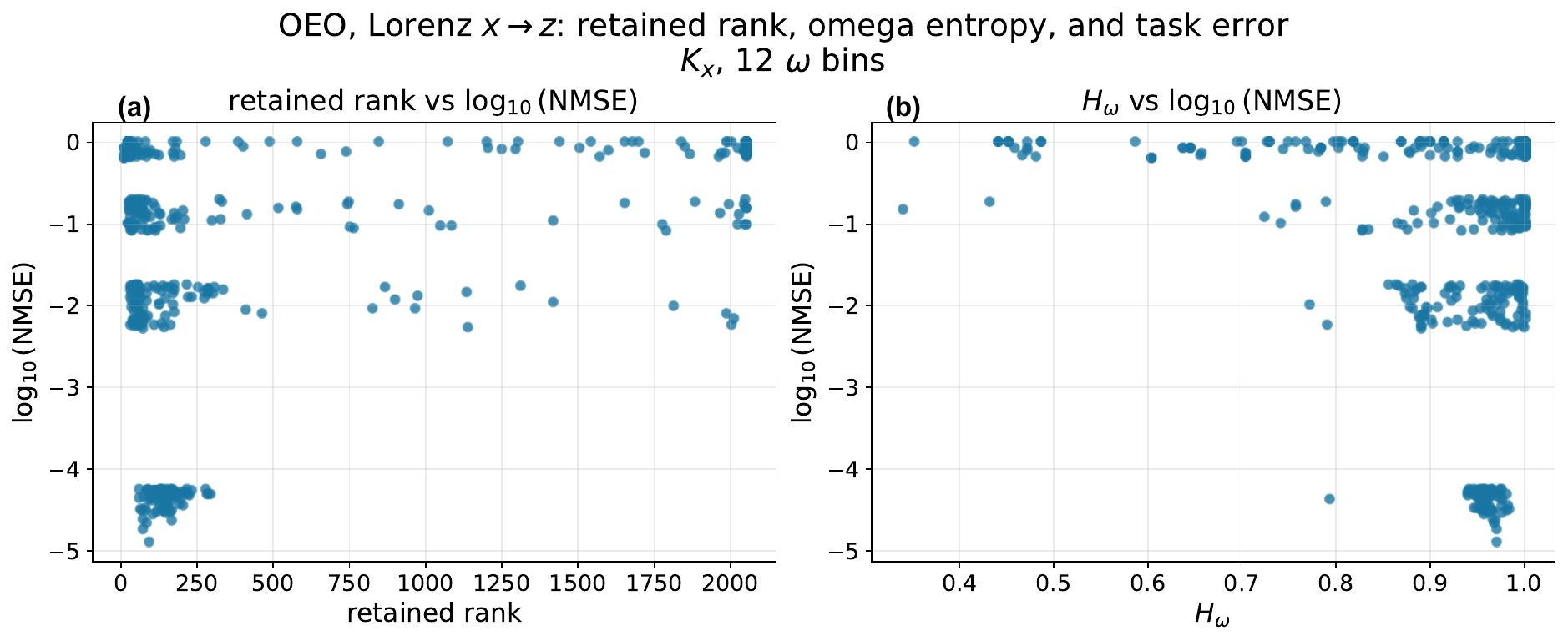}
 \caption{(Color online) Spectral descriptors and performance for the Lorenz $x\to z$ task using the OEO reservoir. (a) Retained rank versus $\log_{10}(\mathrm{NMSE})$. (b) Angular-frequency entropy versus the same error measure. Both panels show the same sampled parameter settings; lower values on the vertical axis indicate better performance.}
 \label{fig:lorenz_oeo_rank_entropy_nmse}
\end{figure*}

Figures~\ref{fig:lorenz_esn_rank_entropy_nmse} and
\ref{fig:lorenz_oeo_rank_entropy_nmse} show the Lorenz reconstruction results.
As in MG, the lowest-error bands lie at relatively small retained ranks,
while higher-error bands extend to much larger ranks. The entropy panels
reveal a model-dependent difference: the best mixed-ESN settings cluster near
$H_{\omega}=0.8$, whereas the best OEO settings lie closer to unity.
In both models, other performance bands overlap these entropy ranges.
The rank and entropy panels therefore provide complementary information,
while neither descriptor alone uniquely specifies the error.

\subsection{R\"ossler $x\to z$}
\label{subsec:results_rossler}

\begin{figure*}[!tbp]
 \centering
 \includegraphics[width=0.90\textwidth]{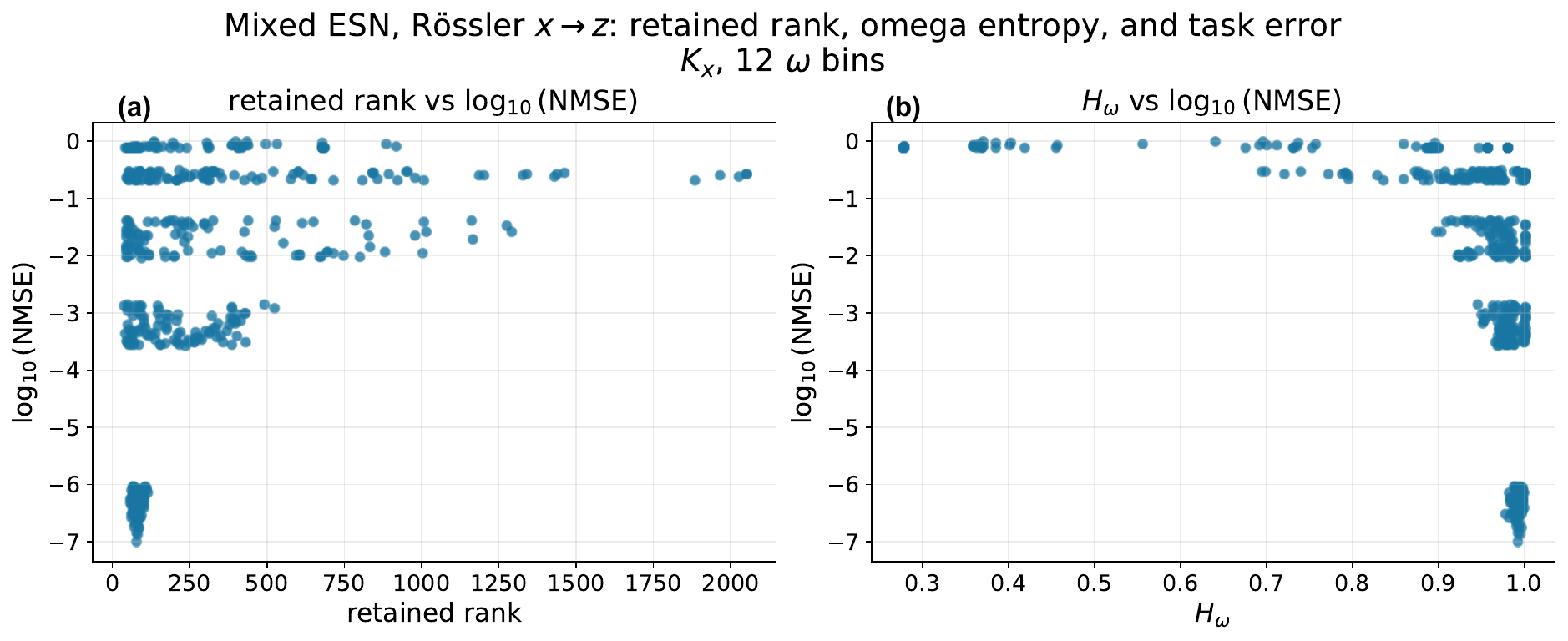}
 \caption{(Color online) Spectral descriptors and performance for the R\"ossler $x\to z$ task using the mixed ESN. (a) Retained rank versus $\log_{10}(\mathrm{NMSE})$. (b) Angular-frequency entropy versus the same error measure. Both panels show the same sampled parameter settings; lower values on the vertical axis indicate better performance.}
 \label{fig:rossler_esn_rank_entropy_nmse}
\end{figure*}

\begin{figure*}[!tbp]
 \centering
 \includegraphics[width=0.90\textwidth]{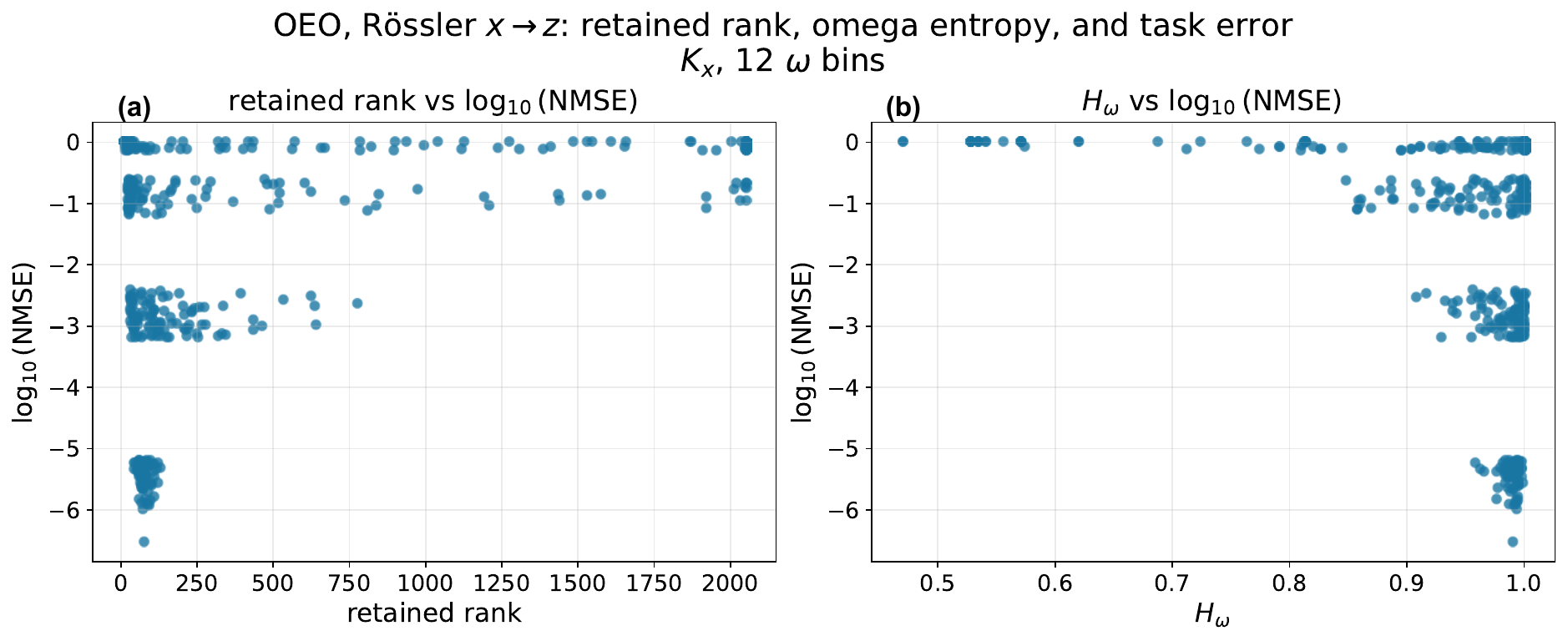}
 \caption{(Color online) Spectral descriptors and performance for the R\"ossler $x\to z$ task using the OEO reservoir. (a) Retained rank versus $\log_{10}(\mathrm{NMSE})$. (b) Angular-frequency entropy versus the same error measure. Both panels show the same sampled parameter settings; lower values on the vertical axis indicate better performance.}
 \label{fig:rossler_oeo_rank_entropy_nmse}
\end{figure*}

Figures~\ref{fig:rossler_esn_rank_entropy_nmse} and
\ref{fig:rossler_oeo_rank_entropy_nmse} show the R\"ossler reconstruction results.
The lowest-error bands in both models occur at small retained ranks and
entropy values close to unity. Unlike MG, the best performance is therefore
compatible with nearly maximal frequency entropy. However, several higher-error
bands also lie near $H_{\omega}=1$, so high frequency diversity is not
sufficient for good performance. The left panels additionally show that the
best settings use only a small part of the available rank range. This contrasts
with the high-rank settings found among the best NARMA10 reservoirs below.

\subsection{NARMA10}
\label{subsec:results_narma10}

\begin{figure*}[!tbp]
 \centering
 \includegraphics[width=0.90\textwidth]{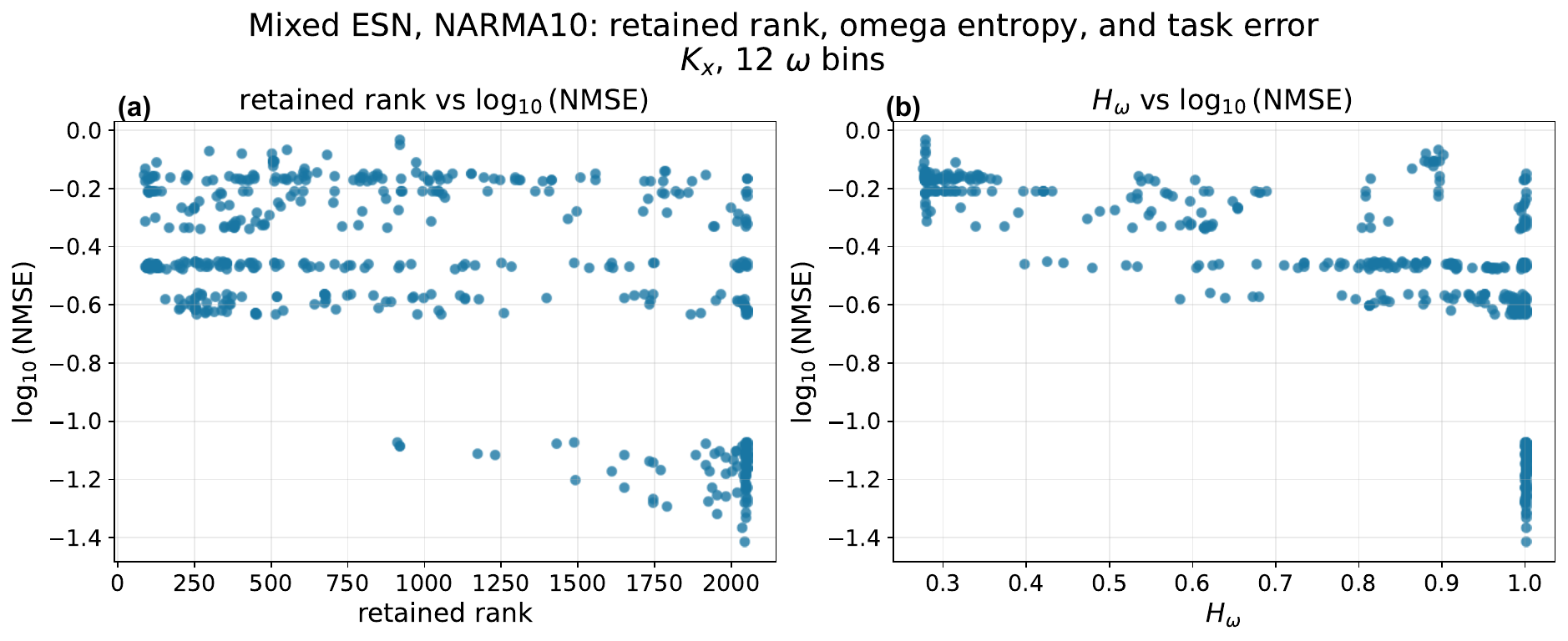}
 \caption{(Color online) Spectral descriptors and performance for the NARMA10 task using the mixed ESN. (a) Retained rank versus $\log_{10}(\mathrm{NMSE})$. (b) Angular-frequency entropy versus the same error measure. Both panels show the same sampled parameter settings; lower values on the vertical axis indicate better performance.}
 \label{fig:narma10_esn_rank_entropy_nmse}
\end{figure*}

\begin{figure*}[!tbp]
 \centering
 \includegraphics[width=0.90\textwidth]{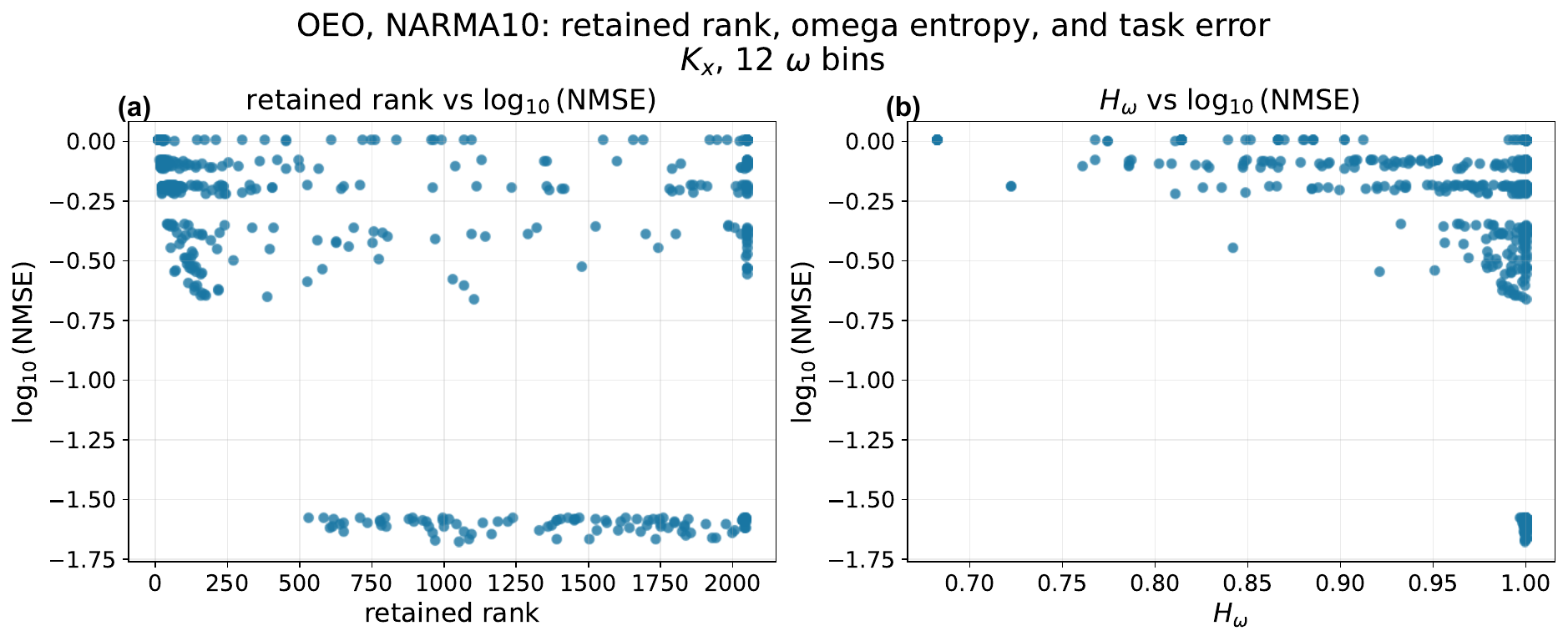}
 \caption{(Color online) Spectral descriptors and performance for the NARMA10 task using the OEO reservoir. (a) Retained rank versus $\log_{10}(\mathrm{NMSE})$. (b) Angular-frequency entropy versus the same error measure. Both panels show the same sampled parameter settings; lower values on the vertical axis indicate better performance.}
 \label{fig:narma10_oeo_rank_entropy_nmse}
\end{figure*}

Figures~\ref{fig:narma10_esn_rank_entropy_nmse} and
\ref{fig:narma10_oeo_rank_entropy_nmse} show the NARMA10 results.
The lowest-error bands again have entropy close to unity, but their retained
ranks differ markedly from those in the deterministic tasks. In the mixed ESN,
the best band is concentrated toward the high-rank end, with some settings
extending to lower ranks. In the OEO reservoir, it spans a broad range from
intermediate to high ranks. Thus, a low retained rank is not a common feature
of high-performing reservoirs across all tasks. Conversely, higher-error
settings also occur near the upper ends of both descriptors, so maximizing
them does not ensure good performance.

The independently varying NARMA10 input may excite additional kernel feature
directions compared with temporally structured deterministic inputs. This
provides a possible interpretation of the broader rank range, but the plots
do not identify the contribution of individual feature directions. Some of
these directions may represent input-history features useful to the task,
whereas others may have little effect on readout accuracy.

\subsection{Comparison across tasks and reservoir models}
\label{subsec:results_comparison}

Across both models, high-performing reservoirs exhibit characteristic,
task-dependent ranges of effective feature dimension and temporal-frequency
diversity. The deterministic tasks favor relatively low retained ranks in the
sampled settings, whereas NARMA10 admits substantially higher ranks. The
entropy associated with the best performance is below unity for MG and the
mixed-ESN Lorenz task, but close to unity for R\"ossler and NARMA10.
These differences rule out a common prescription to increase or decrease
either descriptor for every task.

The complementary roles of the descriptors become clear when comparing
R\"ossler and NARMA10: their best-performing settings both have frequency
entropy close to unity, yet their retained ranks differ substantially.
Conversely, MG and R\"ossler both favor relatively low ranks but differ in
the frequency diversity associated with their best performance. These
contrasts occur in both reservoir models. Thus, considering both descriptors
distinguishes aspects of favorable dynamics that either descriptor alone
leaves unresolved.

Taken together, the two sets of scatter plots provide complementary
characterizations of favorable reservoir dynamics across different implementations.
They show associations between task performance and the ranges of the two
descriptors, rather than establishing a unique mapping from the descriptors
to performance. The overlap between performance bands and the differences
between models indicate that these statistics should be interpreted under a
specified task, input protocol, and numerical estimation procedure.

\section{Conclusion}
\label{sec:conclusion}

We investigated how reservoir dynamical complexity is associated with task
performance using two complementary descriptors obtained from the kEDMD algorithm with a
Nystr\"om approximation. Angular-frequency entropy $H_{\omega}$ characterizes
temporal-frequency diversity, while retained rank $r_{\mathrm{ret}}$
characterizes the effective dimension of the numerically resolved kernel
feature space. We applied a common analysis procedure to state sequences from
a mixed ESN and an OEO reservoir model in numerical experiments on MG, Lorenz,
R\"ossler, and NARMA10 tasks.

Across both reservoir models, high-performing settings exhibit characteristic,
task-dependent ranges of effective feature dimension and temporal-frequency
diversity. In particular, the best-performing R\"ossler and NARMA10 settings
both have frequency entropy close to unity but differ substantially in
retained rank. Conversely, MG and R\"ossler favor relatively low ranks while
differing in their associated frequency diversity. These contrasts, observed
in both models, demonstrate the complementary roles of the descriptors:
either descriptor alone leaves differences between favorable dynamics
unresolved. Increasing either descriptor therefore does not provide a
universal rule for improving performance.

These descriptors summarize dynamics observed under a prescribed input
protocol and depend on the kernel and numerical estimation settings. The
overlap between performance bands also shows that neither descriptor alone
uniquely determines performance; the present results do not establish a
predictive mapping from the pair of descriptors to task error. Future work
should examine how explicitly accounting for the input helps distinguish
internal reservoir dynamics from input-induced responses, and test the
robustness of the observed relationships across input protocols, estimation
settings, and additional reservoir implementations. The present results
establish a common descriptive framework in which effective feature dimension
and temporal-frequency diversity reveal distinct, task-dependent aspects of
high-performing reservoir dynamics.

\appendix

\section{Extended Dynamic Mode Decomposition}
\label{app:edmd}

The EDMD algorithm is a data-driven method that approximates the Koopman operator
on a subspace spanned by finitely many observables \cite{Williams2015_EDMD}.
Consider snapshot pairs from the autonomous map $\bm{y}=\bm{F}(\bm{x})$,
\begin{equation}
  \{(\bm{x}_m,\bm{y}_m)\}_{m=1}^{M},
  \label{eq:app_snapshot_pairs}
\end{equation}
and a dictionary of $N_{\mathrm{dic}}$ observables,
\begin{equation}
  \bm{\psi}(\bm{x})=
  \begin{bmatrix}
    \psi_1(\bm{x})&\cdots&\psi_{N_{\mathrm{dic}}}(\bm{x})
  \end{bmatrix}^{\top}.
  \label{eq:app_dictionary_vector}
\end{equation}
The dictionary can include monomials, radial basis functions, or delay
coordinates. Define the data matrices
\begin{equation}
  \Psi_X=
  \begin{bmatrix}
    \bm{\psi}(\bm{x}_1)^{\top}\\[-1mm]
    \vdots\\[-1mm]
    \bm{\psi}(\bm{x}_M)^{\top}
  \end{bmatrix},
  \qquad
  \Psi_Y=
  \begin{bmatrix}
    \bm{\psi}(\bm{y}_1)^{\top}\\[-1mm]
    \vdots\\[-1mm]
    \bm{\psi}(\bm{y}_M)^{\top}
  \end{bmatrix}.
  \label{eq:app_edmd_data_matrices}
\end{equation}
The EDMD algorithm obtains the finite-dimensional operator $K$ satisfying
\begin{equation}
  \Psi_Y\simeq\Psi_X K,
  \label{eq:app_edmd_relation}
\end{equation}
in the least-squares sense. The solution is
\begin{equation}
  K=\Psi_X^{+}\Psi_Y=G^{+}A,
  \qquad
  G=\Psi_X^{\top}\Psi_X,
  \quad
  A=\Psi_X^{\top}\Psi_Y,
  \label{eq:app_edmd_solution_ga}
\end{equation}
where $+$ denotes the Moore--Penrose pseudoinverse. The eigenvalues of $K$
approximate Koopman eigenvalues within the finite-dimensional subspace spanned
by the selected dictionary. For a right eigenvector $\bm{v}_j$,
$\varphi_j(\bm{x})=\bm{\psi}(\bm{x})^{\top}\bm{v}_j$ gives an approximate
eigenfunction.

In numerical calculations, the pseudoinverse can amplify directions associated
with small singular values of $G$, making eigenvalues sensitive to data length
and noise. We therefore use the singular value decomposition (SVD)
$G=V\Sigma V^{*}$ and retain only directions satisfying
$\sigma_i/\sigma_{\max}\ge\varepsilon_{\mathrm{SVD}}$. Examining convergence
while varying the retained rank and $\varepsilon_{\mathrm{SVD}}$ helps
distinguish insufficient dictionary expressiveness from numerical instability. A quadratic
monomial dictionary for a $d$-dimensional state contains
$1+d+d(d+1)/2$ terms, and the dimension grows combinatorially for higher
degrees. This growth motivates the kernel method used for the high-dimensional
reservoir states in the main analysis.

The EDMD algorithm provides the finite-dictionary formulation underlying the
kernel approximation used in the main analysis.

\section{Kernel Extended Dynamic Mode Decomposition}
\label{app:kedmd}

This appendix summarizes the kernel formulation, the
Nystr\"om approximation, and the numerical settings used
in this study.

\subsection{Kernel formulation}
\label{app:kernel_formulation}

For a high-dimensional state, an explicit polynomial dictionary grows rapidly.
The kEDMD algorithm uses a positive-definite kernel
\begin{equation}
  k(\bm{x},\bm{y})
  =\langle\phi_{\mathcal{H}}(\bm{x}),
  \phi_{\mathcal{H}}(\bm{y})\rangle_{\mathcal{H}},
  \label{eq:app_kernel_definition}
\end{equation}
to evaluate inner products in the reproducing-kernel Hilbert space
$\mathcal{H}$ using only kernel evaluations \cite{Williams2015_KEDMD}. It can
therefore treat a nonlinear observable space without explicitly enumerating the
feature map $\phi_{\mathcal{H}}$.

From the snapshot pairs in Eq.~\eqref{eq:app_snapshot_pairs}, define the Gram
and time-shifted matrices by
\begin{align}
  \widehat{G}_{ij}&=k(\bm{x}_i,\bm{x}_j),\\
  \widehat{A}_{ij}&=k(\bm{y}_i,\bm{x}_j).
  \label{eq:app_kedmd_gram_matrices}
\end{align}
The finite-sample operator in the Williams-type kEDMD algorithm is
\begin{equation}
  \widehat{K}=\widehat{G}^{+}\widehat{A},
  \label{eq:app_kedmd_operator}
\end{equation}
or, with regularization,
\begin{equation}
  \widehat{K}_{\eta}
  =(\widehat{G}+\eta I)^{-1}\widehat{A}.
  \label{eq:app_kedmd_regularized_operator}
\end{equation}
Approximate Koopman eigenvalues are obtained from
\begin{equation}
  \widehat{K}\bm{v}_j=\lambda_j\bm{v}_j.
  \label{eq:app_kedmd_eigenproblem}
\end{equation}
At a new point $\bm{x}$, an eigenfunction can be evaluated as
\begin{equation}
  \varphi_j(\bm{x})
  \simeq\sum_{m=1}^{M}c_{jm}k(\bm{x},\bm{x}_m),
  \label{eq:app_kedmd_eigenfunction_eval}
\end{equation}
where $c_{jm}$ depends on the normalization convention. We primarily use the
eigenvalue distribution and convert it to decay rates and angular frequencies
using Eq.~\eqref{eq:sigma_omega_definition}.

The state kernel is the Gaussian kernel
\begin{equation}
  k_x(\bm{x},\bm{y})
  =\exp\!\left[-\frac{\|\bm{x}-\bm{y}\|_2^2}{2\epsilon_x^2}\right].
  \label{eq:app_gaussian_kernel}
\end{equation}
A smaller $\epsilon_x$ produces a more localized kernel and, under finite
sampling, may fail to resolve relationships beyond immediate neighbors. If
$\epsilon_x$ is too large, kernel values for distinct states become similar,
which can reduce the effective rank of the Gram matrix and make it ill
conditioned. We therefore set the bandwidth from the distance distribution in
the analyzed data.

\subsection{Nystr\"om approximation}
\label{app:nystrom_kedmd}

Because $\widehat{G}$ and $\widehat{A}$ are $M\times M$, the full kEDMD algorithm requires
$\mathcal{O}(M^2)$ memory and up to $\mathcal{O}(M^3)$ computation for a dense
eigendecomposition. To analyze long reservoir time series, we use the
Nystr\"om method for low-rank kernel-matrix approximation
\cite{WilliamsSeeger2001,DrineasMahoney2005}. Here, we apply this approximation to the kEDMD
kernel matrices using $L\ll M$ landmarks. We construct an $M\times L$ kernel
matrix between all samples and the landmarks and an $L\times L$ Gram matrix
among landmarks. Specifically, let
$\bm{z}_{\ell}=\bm{x}_{i_{\ell}}$ ($\ell=1,\ldots,L$) denote the landmarks and
define
\begin{align}
  W_{\ell m}&=k(\bm{z}_{\ell},\bm{z}_m),\\
  (C_X)_{i\ell}&=k(\bm{x}_i,\bm{z}_{\ell}),\qquad
  (C_Y)_{i\ell}=k(\bm{y}_i,\bm{z}_{\ell}).
  \label{eq:app_nystrom_blocks}
\end{align}
The two full kernel matrices are then approximated as
\begin{equation}
  \widehat{G}\simeq C_XW^{+}C_X^{\mathsf T},\qquad
  \widehat{A}\simeq C_YW^{+}C_X^{\mathsf T}.
  \label{eq:app_nystrom_full_approximation}
\end{equation}
After the first numerical truncation, write the landmark eigendecomposition as
\begin{equation}
  W\simeq Q\Lambda_WQ^{\mathsf T},\qquad
  \Lambda_W=\operatorname{diag}(w_1,\ldots,w_q),
  \qquad w_a>0,\quad q\le L,
  \label{eq:app_nystrom_landmark_eigendecomposition}
\end{equation}
and introduce the Nystr\"om feature matrices
\begin{equation}
  F=C_XQ\Lambda_W^{-1/2},\qquad
  D=C_YQ\Lambda_W^{-1/2}.
  \label{eq:app_nystrom_features}
\end{equation}
Thus, $\widehat{G}\simeq FF^{\mathsf T}$, while its nonzero eigenvalues and
eigendirections can be obtained from the much smaller matrix
$H=F^{\mathsf T}F\in\mathbb{R}^{q\times q}$ or, equivalently, from a thin SVD
$F=U\Sigma V^{\mathsf T}$. Let $U_r$ contain the left singular vectors retained
after the cumulative-mass truncation and let
$S_r=\operatorname{diag}(s_1,\ldots,s_r)$, where the retained Gram eigenvalues
$\Sigma_{jj}^{2}$ have been relabeled as $s_1,\ldots,s_r$. The reduced
Williams-type kEDMD matrix used in the eigenvalue problem is
\begin{align}
  \widehat{A}_{\mathrm{Nys}}
  &=C_YQ\Lambda_W^{-1}Q^{\mathsf T}C_X^{\mathsf T},\\
  \widetilde{K}_{\mathrm{Nys}}
  &=S_r^{-1}U_r^{\mathsf T}\widehat{A}_{\mathrm{Nys}}U_r.
  \label{eq:app_nystrom_reduced_operator}
\end{align}
Its eigenvalues approximate the kEDMD spectrum. This construction stores the
$M\times L$ cross-kernel matrices rather than the full $M\times M$ matrices;
the leading memory requirement is $\mathcal{O}(ML)$ and the dense algebra costs
approximately $\mathcal{O}(ML^2+L^3)$. Solving the eigenvalue problem in the
retained space of rank $r\le q\le L$ therefore makes the long time-series
analysis feasible.

\subsection{Numerical implementation}
\label{app:kedmd_numerical_implementation}

Using a fixed random seed, we sample $L$ points without replacement from the
entire $M$-point time series. The Gaussian-kernel bandwidth is the median
Euclidean distance estimated from 50000 randomly sampled pairs. If $w_j$ are
the eigenvalues of the landmark Gram matrix, we remove directions satisfying
$w_j\le\max(10^{-12},10^{-10}\max(\max_j w_j,1))$ for numerical stability. We then
sort the eigenvalues of the reduced Gram matrix incorporating all samples in
ascending order and retain directions such that the cumulative removed Gram
mass is less than $10^{-8}$ of the total. Thus, the retained rank used in the
main text is not the landmark count itself, but the number of feature directions
used in the Koopman eigenvalue problem after these two truncation stages.

Because the eigenvalues obtained with the Nystr\"om approximation
also depend on the landmark subset, all performance-band comparisons use the
same sampling seed, bandwidth-selection method, and numerical truncation conditions.
The main analysis uses $M=40000$, $L=2048$, and only the state kernel $K_x$.

\begin{acknowledgments}
This work was supported in part by JST FOREST Program (Grant Number JPMJFR216K, Japan).
\end{acknowledgments}

\end{document}